\documentclass{article}
\usepackage{microtype}
\usepackage{graphicx}
\usepackage{booktabs}
\usepackage{xcolor}
\usepackage[hyperfootnotes=false]{hyperref}

\usepackage[preprint]{icml2027}
\usepackage{etoolbox}
\makeatletter
\patchcmd{\printAffiliationsAndNotice}
  {{ }Correspondence to: \icmlcorrespondingauthor@text.}
  {\par\noindent\firstAuthorContact
   \par\noindent\icmlcorrespondingauthor@text}
  {}{\PackageError{preprint}{Cannot format author contacts}{}}
\patchcmd{\icmlcorrespondingauthor}{, }{\par\noindent}
  {}{\PackageError{preprint}{Cannot separate author contacts}{}}
\makeatother
\hypersetup{pdfsubject={Preprint on instruction following in vision-language-action models}}
\usepackage{amsmath,amssymb,amsthm}
\newtheorem{theorem}{Theorem}

\newcommand{\norm}[2][2]{\lVert #2\rVert_{#1}}
\newcommand{\clip}{\operatorname{clip}}
\newcommand{\avg}{\operatorname{mean}}
\definecolor{cfGround}{HTML}{F9E5DA}
\definecolor{cfSuccess}{HTML}{E2EDF9}
\newcommand{\cfTag}[2]{{%
  \setlength{\fboxsep}{0pt}%
  \colorbox{#1}{\rule[-.28em]{0pt}{1.04em}#2}}}
\newcommand{\cfG}[1]{\cfTag{cfGround}{\makebox[2.5em][c]{#1}}}
\newcommand{\cfS}[1]{\cfTag{cfSuccess}{\makebox[2.5em][c]{#1}}}
\newcommand{\dcNullDist}{0.3581}
\newcommand{\dcNounDist}{0.0328}
\newcommand{\dcLocDist}{0.0225}
\newcommand{\dcProbeN}{37}
\newcommand{\dcProbeTasks}{3}
\newcommand{\dcInstrVar}{3.57}
\newcommand{\dcSLFStart}{0.938}
\newcommand{\dcSLFEnd}{0.00016}
\newcommand{\dcCiraErr}{0.00023}
\newcommand{\dcIgaGain}{+0.00025}
\newcommand{\dcGripExtreme}{5.0}
\newcommand{\dcCiraA}{14.47}
\newcommand{\dcCiraB}{27.41}
\newcommand{\dcCiraHits}{3/14}
\newcommand{\dcSteps}{3,600}
\newcommand{\dcPriorSteps}{4,001}

\newcommand{\dcLossWeight}{1.5}
\newcommand{\dcClean}{126}
\newcommand{\dcTotalCandidates}{261}
\newcommand{\dcDataCount}{3,250}
\newcommand{\dcNativeCount}{800}
\newcommand{\dcTasks}{65}
\newcommand{\dcRetain}{99.48}
\newcommand{\dcKeepStudent}{99.87}
\newcommand{\dcNativeG}{95.88}
\newcommand{\dcNativeStudent}{96.25}
\newcommand{\dcNativeBase}{96.38}
\newcommand{\dcGoalTrans}{1.99}
\newcommand{\dcGoalRot}{2.52}
\newcommand{\dcNewTrans}{1.09}
\newcommand{\dcNewRot}{1.11}
\newcommand{\dcGateMax}{84.11}
\newcommand{\dcOodWins}{30}
\newcommand{\dcGainSuc}{2.48}
\newcommand{\dcDualCoreGrd}{16.20}
\newcommand{\dcDualCoreSuc}{4.68}
\newcommand{\dcDualCoreBias}{67.32}
\newcommand{\dcDualCoreBiasSuc}{59.78}
\newcommand{\dcDualHeldSuc}{4.61}
\newcommand{\dcVACoreSuc}{2.20}
\newcommand{\dcVAHeldSuc}{2.39}
\newcommand{\dcVAOodGrd}{13.20}
\newcommand{\dcVAOodSuc}{0.67}
\newcommand{\dcSoloCoreGrd}{8.57}
\newcommand{\dcSoloCoreSuc}{1.23}
\newcommand{\dcSoloCoreBias}{77.82}
\newcommand{\dcSoloCoreBiasSuc}{71.08}
\newcommand{\dcBaseCoreGrd}{6.45}
\newcommand{\dcBaseCoreSuc}{0.30}
\newcommand{\dcBaseCoreBias}{82.32}
\newcommand{\dcBaseCoreBiasSuc}{77.70}
\newcommand{\dcGoalFull}{16.50}
\newcommand{\dcShiftRp}{1.06}
\newcommand{\dcShiftStage}{1.30}
\newcommand{\dcNativeGainVA}{37.25}
\newcommand{\dcGripOobEpTF}{86.38}
\newcommand{\dcGripOobStepTF}{2.00}
\newcommand{\dcGripOobEpVA}{83.12}
\newcommand{\dcGripOobStepVA}{6.92}
\newcommand{\dcWallBase}{207.18}
\newcommand{\dcWallTF}{277.75}
\newcommand{\dcWallVAEst}{398.21}
\newcommand{\dcWallSolo}{192.08}
\newcommand{\dcWallSDL}{307.31}
\newcommand{\dcHzSolo}{41.65}
\newcommand{\dcHzSDL}{26.03}
\newcommand{\dcMemSolo}{15.56}
\newcommand{\dcMemSDL}{15.62}
\newcommand{\dcMemVAEst}{31.13}
\newcommand{\dcMBCNativeOne}{95.50}
\newcommand{\dcMBCCoreFGOne}{5.45}
\newcommand{\dcMBCCoreFSOne}{0.33}
\newcommand{\dcMBCNativeSDL}{97.13}
\newcommand{\dcMBCCoreFGSDL}{8.18}
\newcommand{\dcMBCCoreFSSDL}{0.98}
\newcommand{\dcMBCCoreBGSDL}{77.37}
\newcommand{\dcMBCCoreBSSDL}{70.98}
\newcommand{\dcMBCGradCos}{-0.0987}
\newcommand{\dcMBCGradRatio}{1.7658}
\newcommand{\dcUnseenFS}{19.67}
\newcommand{\dcUnseenCatCCOne}{73.33}
\newcommand{\dcPiBaseNat}{90.38}
\newcommand{\dcPiTFNat}{19.38}
\newcommand{\dcPiSDLNat}{85.25}
\newcommand{\dcPiSDLRet}{94.33}
\newcommand{\dcPiBaseSpFS}{32.67}
\newcommand{\dcPiTFSpFS}{17.67}
\newcommand{\dcPiSDLSpFS}{39.67}
\newcommand{\dcPiSDLGain}{7.00}
\newcommand{\dcPiSDLGainTF}{22.00}
\newcommand{\dcPiSDLOverhead}{3.56}
\newcommand{\dcMatchedFG}{8.02}
\newcommand{\dcMatchedFS}{3.70}

\newcommand{\dcMatchedSoloFG}{3.12}
\newcommand{\dcMatchedSoloFS}{0.90}
\newcommand{\dcMatchedFiveFS}{1.20}
\newcommand{\dcMatchedWil}{0.0625}

\newcommand{\dcProbeTotal}{36}
\newcommand{\dcProbeNegative}{24}
\newcommand{\dcPeakDelta}{0.06}
\newcommand{\dcTFOverhead}{29.56}
\newcommand{\dcVAParallel}{207.19}
\newcommand{\dcUnseenPairs}{0/60}
\newcommand{\dcUnseenGain}{7.33}
\newcommand{\dcUnseenGainBC}{7.67}
\newcommand{\dcUnseenTaskBound}{0.16}
\newcommand{\dcPiGoal}{81.00}
\newcommand{\dcPiLong}{69.00}
\newcommand{\dcPiSpWil}{0.03125}
\newcommand{\dcPiSpT}{0.03074}
\newcommand{\dcPiSpMc}{0.00123}
\newcommand{\dcAuditCleanPairs}{78,432}
\newcommand{\dcAuditGripOOBRaw}{28.26}
\newcommand{\dcAuditGripOOBCond}{18.17}
\newcommand{\dcAuditGripOOBPseudo}{0.00}
\newcommand{\dcAuditSpecCond}{0.0582}
\newcommand{\dcAuditSpecPseudo}{0.1629}
\newcommand{\dcAuditSatPseudo}{1.78}
\newcommand{\dcAuditSatDemo}{2.69}
\newcommand{\dcAuditSepStates}{2,036}
\newcommand{\dcAuditSepTasks}{61}
\newcommand{\dcAuditSepWinPseudo}{37.97}
\newcommand{\dcAuditSepPullPseudo}{60.41}
\newcommand{\dcAuditSepNetPseudo}{-1.235}
\newcommand{\dcAuditSepWinGainState}{4.81}
\newcommand{\dcAuditSepWinGainTask}{4.18}
\newcommand{\dcAuditSepWinWil}{\ensuremath{9.40\times10^{-5}}}
\newcommand{\dcAuditSepPullDropState}{4.03}
\newcommand{\dcAuditSepPullDropTask}{3.52}
\newcommand{\dcAuditSepPullWil}{\ensuremath{1.81\times10^{-4}}}
\newcommand{\dcAuditSepNetGainTask}{0.240}
\newcommand{\dcAuditSepNetWil}{0.0230}
\newcommand{\dcAuditResCos}{0.6986}
\newcommand{\dcAuditObjResp}{0.1383}
\newcommand{\dcAuditSpaResp}{0.3429}
\newcommand{\dcAuditSpaQFourCond}{47.33}
\newcommand{\dcAuditSpaQFourPseudo}{72.67}
\newcommand{\dcAuditTeacherFG}{28.56}
\newcommand{\dcAuditTeacherFS}{12.44}
\newcommand{\dcAuditScale}{2.80}
\newcommand{\dcAuditSepWinCond}{33.15}
\newcommand{\dcAuditSepPullCond}{64.44}
\newcommand{\dcAuditObjWin}{1.65}
\newcommand{\dcAuditQuartiles}{0.00, 0.94, 3.59 and 11.09}
\newcommand{\dcAuditNative}{400}
\newcommand{\dcAuditNativeDelta}{0.407}
\newcommand{\dcAuditNativeWil}{9.45\times10^{-5}}
\newcommand{\dcAuditTeacherGainFG}{12.56}
\newcommand{\dcAuditTeacherGainFS}{7.56}
\newcommand{\dcAuditFracFG}{79.4}
\newcommand{\dcAuditFracFS}{59.8}
\newcommand{\dcAuditCosCut}{0.85}
\newcommand{\dcAuditDistCut}{3}
\newcommand{\dcAuditOnline}{900}
\newcommand{\dcAuditStates}{2,600}
\newcommand{\dcAuditDistinct}{2,560}
\newcommand{\dcAuditReplay}{1,050}
\newcommand{\dcAuditTeacherSpaWil}{0.0625}
\newcommand{\dcAuditGripRawSep}{0.49}
\newcommand{\dcAuditGripCut}{0.5}
\newcommand{\dcAuditDistGain}{3}
\newcommand{\dcAuditDistCap}{0.80}
\newcommand{\dcAuditSpaQGain}{25.33}
\newcommand{\dcAuditStudentWin}{36.05}
\newcommand{\dcAuditTie}{1.62}
\newcommand{\dcCondNativeOne}{96.13}
\newcommand{\dcCondCoreFGOne}{6.37}
\newcommand{\dcCondCoreFSOne}{0.27}
\newcommand{\dcCondNativeSDL}{95.75}
\newcommand{\dcCondCoreFGSDL}{8.52}
\newcommand{\dcCondCoreFSSDL}{1.00}
\newcommand{\dcRawNativeOne}{94.50}
\newcommand{\dcRawCoreFGOne}{8.45}
\newcommand{\dcRawCoreFSOne}{1.23}
\newcommand{\dcRawNativeSDL}{93.88}
\newcommand{\dcRawCoreFGSDL}{15.93}
\newcommand{\dcRawCoreFSSDL}{4.55}
\newcommand{\dcRawNativeGapOne}{1.75}
\newcommand{\dcRawNativeGapSDL}{2.00}
\newcommand{\dcLooNoLatchGoal}{92.50}
\newcommand{\dcLooNoLatchSpaFG}{40.53}
\newcommand{\dcLooNoLatchSpaFS}{13.87}
\newcommand{\dcLooNoLatchOodFS}{2.80}
\newcommand{\dcLooNoWristGoal}{95.00}
\newcommand{\dcLooNoWristSpaFG}{30.27}
\newcommand{\dcLooNoWristSpaFS}{12.67}
\newcommand{\dcLooNoWristOodBS}{58.27}
\newcommand{\dcLooNoProjGoal}{93.50}
\newcommand{\dcLooNoProjSpaFG}{34.53}
\newcommand{\dcLooNoProjSpaFS}{13.33}
\newcommand{\dcAuditMainPrior}{Prior & $-0.2069$ & $-1.692$ & 32.02 & 65.47 & 0.00 \\}
\newcommand{\dcAuditMainCond}{Conditional & $-0.1923$ & $-1.522$ & \dcAuditSepWinCond & \dcAuditSepPullCond & 0.00 \\}
\newcommand{\dcAuditMainRaw}{Raw CAG & $-0.1366$ & $-1.220$ & 37.97 & 60.41 & \dcAuditGripRawSep \\}
\newcommand{\dcAuditMainPseudo}{Pseudo-label & $-0.1386$ & $\dcAuditSepNetPseudo$ & \dcAuditSepWinPseudo & \dcAuditSepPullPseudo & \dcAuditGripOOBPseudo \\}
\newcommand{\dcAuditMainStudent}{DeCAD (1x) & $-0.1626$ & $-1.314$ & \dcAuditStudentWin & 62.03 & 0.00 \\}

\icmltitlerunning{Decoupled Counterfactual Action Distillation}
\begin{document}
\twocolumn[
\icmltitle{Decoupled Counterfactual Action Distillation: Resolving the Debiasing-Manipulation Conflict in Vision-Language-Action Models}
\icmlsetsymbol{corr}{\textdagger}
\begin{icmlauthorlist}
  \icmlauthor{Jinyi Li}{instA}
  \icmlauthor{Jingbo Wang}{instA}
  \icmlauthor{Xuemiao Xu}{instA,corr}
  \icmlauthor{Zilai Wang}{instA}
  \icmlauthor{Yiyang Yao}{instA}
  \icmlauthor{Dijia Zhan}{instA}
  \icmlauthor{Jie Tang}{instA,corr}
\end{icmlauthorlist}
\icmlaffiliation{instA}{South China University of Technology, Guangzhou, China}
\gdef\firstAuthorContact{Jinyi Li \textless{}csjinyili@mail.scut.edu.cn\textgreater{}}
\icmlcorrespondingauthor{Xuemiao Xu}{\mbox{xuemx@scut.edu.cn}}
\icmlcorrespondingauthor{Jie Tang}{\mbox{cstangjie@scut.edu.cn}}

\icmlkeywords{robot learning, vision-language-action models, counterfactual evaluation}
\vskip 0.06in
\noindent\begin{minipage}{\textwidth}
\captionsetup{type=figure}
\centering
\includegraphics[width=\linewidth]{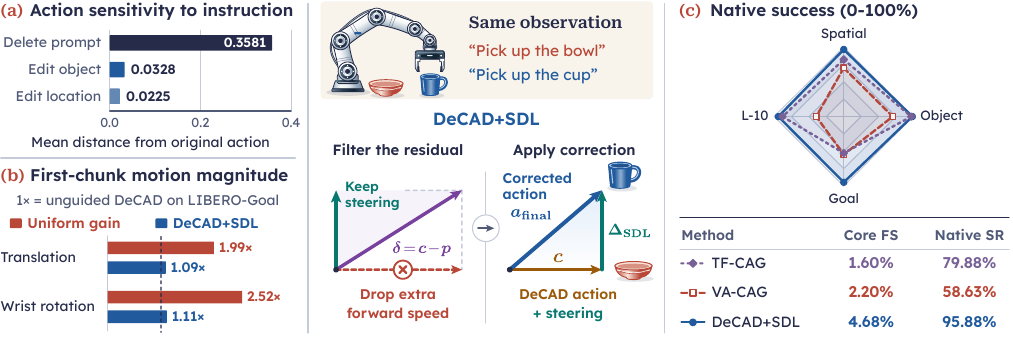}
\caption{\textbf{Steering the reach while preserving the grasp.} For student and prior translations $c,p$, SDL filters $c-p$ and adds $\Delta_{\mathrm{SDL}}$ to $c$ to steer toward the cup. (a) Action shifts on \dcProbeN{} frames. (b) First-chunk norms relative to DeCAD on 200 LIBERO-Goal starts. (c) Native SR and core LIBERO-CF FS.}
\label{fig:diag}
\end{minipage}\par

\vskip 0.06in
]
\printAffiliationsAndNotice{%
  \hspace*{\dimexpr\footnotesep-1.8em\relax}%
  \textsuperscript{\textdagger}\,Corresponding authors.\\}
\begin{abstract}
Vision-language-action (VLA) policies achieve high in-distribution accuracy, yet often fall back on \emph{vision shortcuts} under counterfactual instructions, executing familiar scene-specific behaviors instead of acting on the requested target. Uniform action-space guidance strengthens language conditioning, but creates a \emph{debiasing-manipulation conflict} that corrupts gripper commands, inflates wrist rotation, and over-accelerates nominal reaches. We propose \textbf{Decoupled Counterfactual Action Distillation (DeCAD)}, which combines expert imitation with bounded counterfactual targets on open-gripper frames using a same-backbone empty-prompt visual prior. Unlike dual-model baselines such as VA-CAG, DeCAD distills this counterfactual behavior into a single-pass 7B policy, running at \dcHzSolo{} actions/s on OpenVLA-OFT while keeping \dcKeepStudent\% of native LIBERO performance. At test time, our optional \textbf{Stage-Dominance Latch (SDL)} shares visual features between the student and prior, latches prior dominance at reach onset, removes hesitant forward acceleration while keeping lateral steering, and turns off pose guidance once gripper closure is predicted. Across four core LIBERO-CF suites, DeCAD+SDL more than doubles mean completion over VA-CAG (\dcDualCoreSuc\% vs.\ \dcVACoreSuc\%) at \dcRetain\% native retention; transferred zero-shot to $\pi_0$-LIBERO, SDL alone raises CF-Spatial completion by \dcPiSDLGain{}\%.
\end{abstract}
\section{Introduction}
\label{sec:intro}

Vision-language-action (VLA) policies adapt pretrained multimodal backbones to map visual observations and language instructions directly to manipulation actions \citep{rt2,openvla,piZero}. In familiar scenes, however, strong scene-instruction collinearity lets visual appearance alone predict the demonstrated task, a robotic instance of shortcut learning and causal confusion \citep{shortcutLearning,causalConfusion,cag}, giving high in-distribution accuracy without real language grounding.

Counterfactual benchmarks like LIBERO-CF expose this \emph{vision shortcut} by pairing familiar scenes with alternative feasible instructions \citep{cag}. Completing a counterfactual command requires redirecting translation, aligning wrist orientation, and timing gripper closure; merely brushing the target registers contact without finishing the task. The main challenge is to strengthen language control over target selection without losing closed-loop dexterity on familiar tasks.

Our empirical diagnosis shows why simple fixes fall short (Section~\ref{sec:diag}). Across \dcProbeN{} matched observations, deleting the instruction shifts actions over ten times more than substituting the target noun or spatial relation (Figure~\ref{fig:diag}(a)), pointing to sensitivity to language \emph{presence} rather than \emph{content}. Auxiliary representation alignment nearly doubles target attention while leaving closed-loop contact unchanged, which motivates supervising actions directly. On the other hand, isotropic action extrapolation, as in Counterfactual Action Guidance (CAG) \citep{cag}, creates a \emph{debiasing-manipulation conflict}: because the conditional-prior residual mixes direction and speed, uniform scaling over-accelerates nominal reaches under hesitant priors and inflates wrist rotation. On 200 LIBERO-Goal starts, uniform guidance scales initial translation and wrist norms to \dcGoalTrans$\times$ and \dcGoalRot$\times$ the unguided baseline (Figure~\ref{fig:diag}(b)), while dual-branch decoding also raises deployment cost (two 7B models for VA-CAG; two passes per chunk for TF-CAG).

Rather than relying only on test-time guidance, we distill counterfactual redirection into the policy during training and decouple test-time corrections across coordinates and manipulation stages. We propose \textbf{Decoupled Counterfactual Action Distillation (DeCAD)}, which pairs standard imitation on every demonstration frame with bounded continuous counterfactual targets on open-gripper reaching frames, constructed from the frozen policy and a same-backbone empty-prompt visual prior. Translation and rotation residuals are bounded separately in normalized action space while keeping the conditional gripper envelope intact; replaying these targets from identical simulator states directly verifies that they steer reaches toward the requested object (Section~\ref{sec:audit}).

After merging the adapted weights, the single-pass student, \textbf{DeCAD (1x)}, needs no online prior: on one RTX 4090 D, it predicts eight actions in a single pass (\dcWallSolo{}\,ms, \dcHzSolo{} actions/s, \dcMemSolo{}\,GB; Table~\ref{tab:efficiency}), raising core LIBERO-CF completion from \dcBaseCoreSuc\% to \dcSoloCoreSuc\% while keeping native accuracy close to baseline (\dcNativeStudent\% vs.\ \dcNativeBase\%). For stronger redirection, our optional \textbf{Stage-Dominance Latch (SDL)} shares visual features across the student and prior, latches prior dominance at reach onset, removes hesitant forward acceleration while preserving lateral steering and braking, tapers bounded wrist corrections, and turns off pose guidance from predicted closure until stable reopening.

Our main contributions are:
\begin{itemize}\setlength{\itemsep}{1pt}\setlength{\parskip}{0pt}\setlength{\topsep}{2pt}
\item \textbf{Diagnosis of bypass and kinematic conflict.} We show how weak sensitivity to semantic edits, intermediate-layer alignment bypass, and isotropic speed/wrist amplification hurt counterfactual completion.
\item \textbf{Decoupled counterfactual distillation.} We propose DeCAD to distill bounded, open-gripper counterfactual targets from a same-backbone visual prior into a single-pass policy with zero extra inference cost.
\item \textbf{Stage- and coordinate-decoupled control.} We design SDL to keep lateral steering during free-space reaching, suppress hesitant forward acceleration, and hand pose control back to the student at grasp onset.
\item \textbf{Paired and cross-backbone evaluation.} DeCAD+SDL more than doubles core LIBERO-CF completion over VA-CAG at \dcRetain\% native OpenVLA-OFT retention \citep{oft} (Figure~\ref{fig:diag}(c)); transferred zero-shot to $\pi_0$-LIBERO, SDL alone raises CF-Spatial completion by \dcPiSDLGain{}\%.
\end{itemize}

\section{Related Work}
\label{sec:related}

\paragraph{Vision-Language-Action Policies.}
Generalist manipulation policies predict action chunks via chunking transformers \citep{act}, visuomotor diffusion \citep{diffusionPolicy,octo,rdt1b}, or adapted VLMs \citep{rt2,openvla}, with recent gains from parallel regression \citep{oft}, compressed tokenization \citep{fast}, flow matching \citep{piZero,piHalf}, 3D spatial grounding \citep{spatialVla}, and visual chain-of-thought \citep{cotVla}. Operating on decoded chunks, SDL applies to both regression and flow-matching backbones.

\paragraph{Vision Shortcuts and Causal Confusion.}
Deep networks and imitation policies often exploit spurious visual correlates over causal signals \citep{shortcutLearning,causalConfusion}. Although LIBERO \citep{libero} and SIMPLER \citep{simplerEnv} evaluate transfer and sim-to-real fidelity, scene-instruction collinearity still causes visual shortcuts, which LIBERO-CF probes by pairing familiar layouts with alternative instructions \citep{cag}. Concurrent work addresses modality imbalance via latent action decomposition \citep{langforce} or Bayesian factorization \citep{bayes}; we likewise use a vision-only prior, using its stage-initial magnitude and alignment to regulate pose corrections.

\paragraph{Guidance, Steering, and Distillation.}
Classifier-free guidance \citep{cfg} has been distilled into single-pass students \citep{progDistill,guidedDistill}, while recent work steers diffusion policies via test-time latent optimization \citep{dsrl}. For VLAs, CAG adapts guidance via an empty prompt (TF-CAG) or separate 7B prior (VA-CAG) \citep{cag}, and OPSD/SDFT distill from modified contexts \citep{opsd,sdft}. DeCAD distills bounded counterfactual targets from a same-backbone prior into a single-pass student.

\section{Empirical Diagnosis}
\label{sec:diag}
\begin{figure*}[t]
\centering
\includegraphics[width=\linewidth]{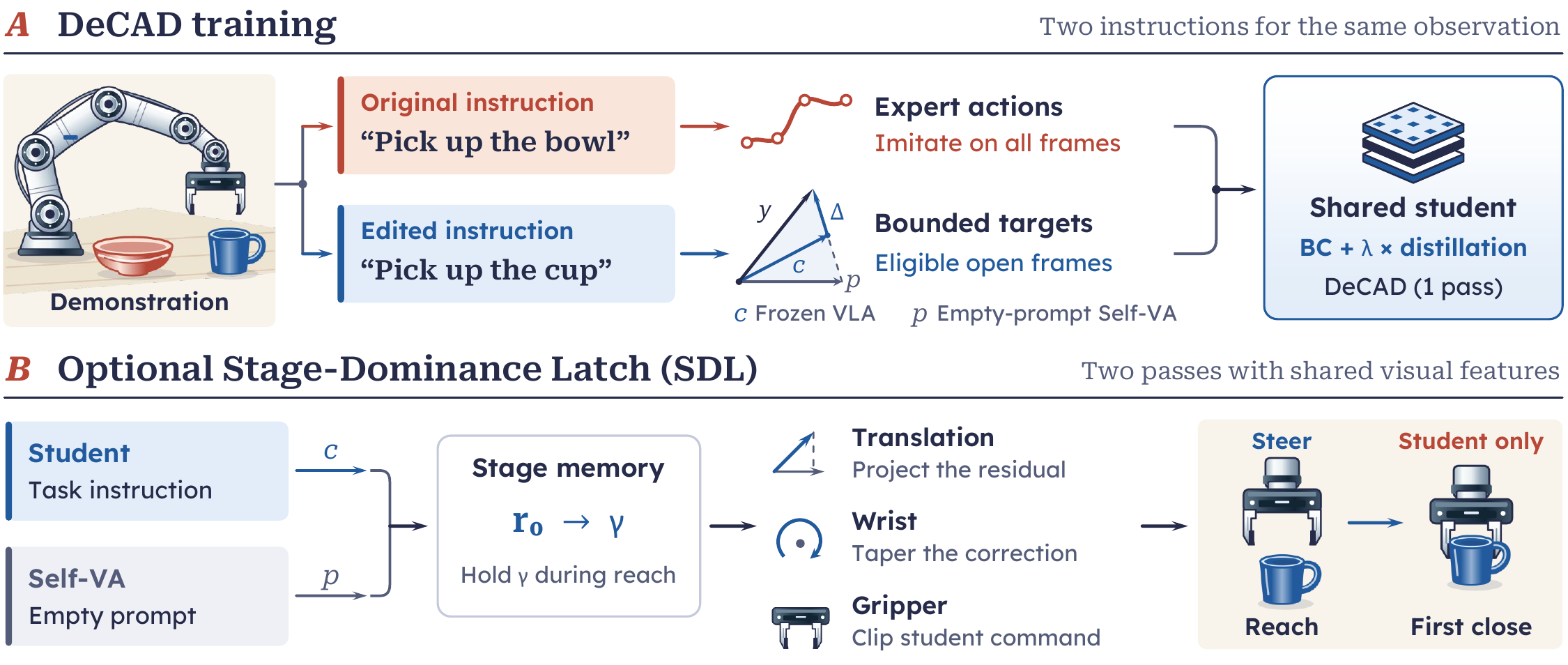}
\caption{\textbf{DeCAD pipeline.} \textbf{(A)} On eligible open-gripper frames, DeCAD clips $c+\Delta$ to form pose target $y$ with bounded residual $\Delta$ along $c-p$ (Eq.~\ref{eq:target}). \textbf{(B)} SDL steers free-space reaching until the first predicted closure.}
\label{fig:overview}
\end{figure*}

We analyze why fine-tuned VLAs respond weakly to semantic edits yet degrade under uniform action-space guidance.

\subsection{Sensitivity to Instruction Edits}
\label{sec:diag_bypass}
Across \dcProbeN{} matched frames from \dcProbeTasks{} LIBERO tasks, deleting the instruction yields a mean action displacement of \dcNullDist{}, whereas substituting the object noun or spatial relation changes actions by only \dcNounDist{} and \dcLocDist{}, respectively (Figure~\ref{fig:diag}(a)). A per-frame variance decomposition attributes only \dcInstrVar\% of action variance to instruction identity. Although prompt deletion also alters token structure, this order-of-magnitude gap shows strong sensitivity to language \emph{presence} but weak sensitivity to semantic \emph{content}.

Intermediate-layer interventions show a similar gap. A semantic-forcing objective reduced its auxiliary loss from \dcSLFStart{} to \dcSLFEnd{}; in a separate experiment, cross-attention alignment nearly doubled target attention (from \dcCiraA\% to \dcCiraB\%) and lowered late-layer feature error to \dcCiraErr{}, yet closed-loop target contact remained identical to behavior cloning (\dcCiraHits{} rollouts). Likewise, an internal instruction gate altered content sensitivity by only \dcIgaGain{}.

This gap is consistent with an action-head null-space bypass, where feature shifts in $\ker J_H(h)$ leave first-order actions invariant. Regardless of the internal mechanism, internal alignment gains need not transfer to closed-loop redirection, motivating direct action-space supervision.

\subsection{The Debiasing-Manipulation Conflict}
\label{sec:diag_conflict}
Isotropic guidance extrapolates $p+\omega(c-p)$ from a visual prior $p$ toward an instructed prediction $c$ uniformly across all seven action coordinates, causing different failure modes across coordinates.

\paragraph{Gripper Envelope.}
When binary gripper predictions disagree, linear extrapolation at $\omega=3$ produces out-of-range commands of $\pm\dcGripExtreme$ (Appendix~\ref{app:proof}). Before clipping, commands exceed $[-1,1]$ in \dcGripOobEpTF\% of native TF-CAG episodes and \dcGripOobEpVA\% of VA-CAG episodes. Although simulator clipping restores the conditional sign and unit magnitude during rollout, such discontinuities corrupt continuous regression targets for distillation and reflect instability at grasp-release transitions.

\paragraph{Hesitant-Prior Parallel Acceleration.}
On LIBERO-Goal, the empty-prompt prior often predicts a slower reach along the instructed direction, $p_x \approx \rho c_x$ with $0 < \rho < 1$. Uniform guidance then scales forward motion by $1 + (\omega - 1)(1 - \rho)$ without correcting heading. Across 200 matched starts, horizon-bounded isotropic guidance inflates first-chunk translation norms to \dcGoalTrans$\times$ the student's norm, compared with \dcNewTrans$\times$ under DeCAD+SDL (Figure~\ref{fig:diag}(b)).

\paragraph{Wrist Amplification.}
On the same starts, first-chunk wrist-rotation norms reach \dcGoalRot$\times$ the student's norm under isotropic guidance versus \dcNewRot$\times$ under DeCAD+SDL. Excessive rotational extrapolation misaligns the gripper prior to contact, causing the fingers to brush the target without enclosing it. Similarly, target contact and task completion diverge sharply in our VA-CAG reproduction on CF-OOD (\dcVAOodGrd\% vs.\ \dcVAOodSuc\%). These findings motivate decoupling pose corrections across both kinematic coordinates and manipulation phases.

\section{Method}
\label{sec:method}

OpenVLA-OFT maps third-person and wrist RGB images, proprioception, and an instruction to an $H\times 7$ normalized action chunk ($H=8$; overview in Figure~\ref{fig:overview}). Each step comprises local translation $x\in\mathbb{R}^3$, axis-angle wrist rotation $r\in\mathbb{R}^3$ and gripper command $q\in[0,1]$ (larger means more open). Subscripts $x,r,q$ index these blocks in the conditional and prior chunks $c,p$. Norm bounds apply to each local three-vector separately (settings in Appendix~\ref{app:settings}).

\subsection{Action-Space Formulation and Affine Equivariance}
\label{sec:affine}

\begin{theorem}[Equivariance of Normalized Action Guidance]
\label{thm:affine}
Let $D(z) = Az + b$ be a shared affine unnormalization decoder for both branches and $W$ a diagonal gain matrix. Then
\begin{equation}
\label{eq:aff}
 D\big(p + W(c - p)\big) = D(p) + W\big(D(c) - D(p)\big)
\end{equation}
holds for all $c, p$ if and only if $AW = WA$. In particular, any coordinate-wise affine action decoder satisfies Eq.~\eqref{eq:aff}.
\end{theorem}

By Theorem~\ref{thm:affine} (proof in Appendix~\ref{app:proof}), coordinate-wise affine decoding commutes with linear guidance before saturation. Anisotropic scaling deforms radial caps, so we bound residuals in normalized space. Clipping $c_q$ to $[0,1]$ before binarization and sign inversion prevents $\pm\dcGripExtreme$ commands.

\subsection{Kinematic-Decoupled Counterfactual Self-Distillation}
\label{sec:student}

\paragraph{Self-Contained Visual Prior (Self-VA).}
We train the visual prior $p$ on native LIBERO demonstrations with empty instructions, adapting only LoRA weights \citep{lora} and the final action-head projection of OpenVLA-OFT. On the same observation, the frozen base policy predicts $c$ under the edited instruction.

\paragraph{Open-Gripper Phase Masking.}
We generate counterfactual instruction edits from training descriptions and filter malformed or self-referential candidates (retaining \dcClean{} of \dcTotalCandidates{}; Appendix~\ref{app:settings}). To confine redirection to free-space reaching rather than post-grasp manipulation, we apply counterfactual supervision only on open-gripper frames (where finger width exceeds the episode midpoint and the recorded gripper command is open), targeting the active-stage clause in multi-stage demonstrations.

\paragraph{Bounded Continuous Distillation Targets.}
Define the direction-preserving $\ell_2$-bounding operator
\begin{equation}
\label{eq:cap}
 B_a(z) = z \min\!\left\{1,\, \frac{a}{\max(\norm{z}, \epsilon)}\right\},
\end{equation}
where $\epsilon > 0$ is a small numerical constant. For an edited instruction, we construct continuous pose ($j \in \{x, r\}$) and gripper targets
\begin{align}
 y_j &= \clip_{[-1,1]}\!\Big(c_j + B_{a_{\mathrm{dist}}}\big((\omega_{\mathrm{dist}} - 1)(c_j - p_j)\big)\Big), \nonumber \\
 y_q &= \clip_{[0,1]}(c_q),
 \label{eq:target}
\end{align}
with $\omega_{\mathrm{dist}}=\dcAuditDistGain$ and $a_{\mathrm{dist}}=\dcAuditDistCap$. Across \dcAuditCleanPairs{} retained frame-edit pairs, the mean pose distance between edits of the same frame grows from \dcAuditSpecCond{} to \dcAuditSpecPseudo{} ($\dcAuditScale\times$), while pose saturation stays below that of demonstrations (\dcAuditSatPseudo\% vs.\ \dcAuditSatDemo\%). Gripper commands fall outside $[0,1]$ on \dcAuditGripOOBRaw\% of valid steps under raw CAG and \dcAuditGripOOBCond\% under $c$, compared with \dcAuditGripOOBPseudo\% under $y$ (Appendix~\ref{app:cache}).

\paragraph{Dual-Branch Optimization.}
Each suite-balanced minibatch $\mathcal{B}$ contains an open-gripper subset $\mathcal{E} \subset \mathcal{B}$ paired with counterfactual targets. For the same observation, the student receives different instructions in the two losses. Every frame contributes an expert behavior-cloning $\ell_1$ loss $\ell_{\mathrm{BC}}(i)$ on the original instruction, while eligible frames additionally contribute a Smooth-$\ell_1$ distillation loss $\ell_{\mathrm{dist}}(i)$ under the edited instruction against Eq.~\eqref{eq:target}:
\begin{equation}
\label{eq:loss}
 \mathcal{L} = \frac{1}{|\mathcal{B}|} \sum_{i \in \mathcal{B}} \ell_{\mathrm{BC}}(i) + \frac{\lambda_{\mathrm{CAD}}}{|\mathcal{E}|} \sum_{i \in \mathcal{E}} \ell_{\mathrm{dist}}(i).
\end{equation}
We use $\lambda_{\mathrm{CAD}}=\dcLossWeight$ for DeCAD and $0$ for matched behavior cloning. We adapt only upper language-model attention layers via LoRA while keeping lower layers, vision encoders, proprioceptive projections, and the action head frozen (Appendix~\ref{app:settings}). Merging these adapters into the base weights yields our single-pass policy, \textbf{DeCAD (1x)}.

\begin{table*}[t]
\centering
\caption{LIBERO-CF results (\%, 50 starts/task, 3,250 paired episodes/policy). Core Avg.\ weights Spatial, Object, Long, and OOD equally; Focused omits the distractor (-). Bold marks best per panel/column (excluding all-zero ties).}
\label{tab:cf_main}
\footnotesize
\setlength{\tabcolsep}{0pt}
\setlength{\fboxsep}{0pt}
\renewcommand{\arraystretch}{0.85}
\setlength{\aboverulesep}{2pt}
\setlength{\belowrulesep}{2pt}
\newcommand{\cfMetric}[3]{\colorbox{#1}{\makebox[#2][c]{\fontsize{8}{10}\selectfont\strut #3}}}
\newcommand{\cfGrounding}{\cfMetric{cfGround}{37pt}{Grounding}}
\newcommand{\cfSuccessLabel}{\cfMetric{cfSuccess}{28pt}{Success}}
\newcommand{\cfPair}{\cfGrounding & \cfSuccessLabel}
\begin{tabular*}{\linewidth}{@{\extracolsep{\fill}}lc*{6}{c@{}c}@{}}
\toprule
Method & Passes & \multicolumn{2}{c}{CF-Spatial} & \multicolumn{2}{c}{CF-Object} &
\multicolumn{2}{c}{CF-Long} & \multicolumn{2}{c}{CF-OOD} &
\multicolumn{2}{c}{Core Avg.} & \multicolumn{2}{c}{CF-Focused} \\
\cmidrule(l{1pt}r{1pt}){3-4}\cmidrule(l{1pt}r{1pt}){5-6}\cmidrule(l{1pt}r{1pt}){7-8}\cmidrule(l{1pt}r{1pt}){9-10}\cmidrule(l{1pt}r{1pt}){11-12}\cmidrule(l{1pt}r{1pt}){13-14}
\multicolumn{2}{@{}l}{\textbf{Panel A: Faithful} $\uparrow$} & \cfPair & \cfPair & \cfPair & \cfPair & \cfPair & \cfPair \\
\midrule
Baseline & 1$\times$ & 6.93 & 1.07 & 1.20 & 0.00 & 11.40 & 0.00 & 6.27 & 0.13 & 6.45 & 0.30 & 32.53 & 14.00 \\
TF-CAG & 2$\times$ & 15.87 & 5.87 & 0.80 & 0.00 & 15.20 & 0.40 & 5.87 & 0.13 & 9.43 & 1.60 & 40.40 & 14.93 \\
VA-CAG & 2$\times$ & 28.00 & 8.13 & \textbf{3.40} & 0.00 & \textbf{17.60} & 0.00 & \textbf{13.20} & 0.67 & 15.55 & 2.20 & 49.60 & 13.60 \\
DeCAD (1x) & 1$\times$ & 17.60 & 4.80 & 1.40 & 0.00 & 11.80 & 0.00 & 3.47 & 0.13 & 8.57 & 1.23 & 42.40 & 16.40 \\
DeCAD+SDL & 2$\times$ & \textbf{35.33} & \textbf{14.13} & 2.20 & 0.00 & 17.40 & \textbf{0.60} & 9.87 & \textbf{4.00} & \textbf{16.20} & \textbf{4.68} & \textbf{55.47} & \textbf{27.60} \\
\midrule
\multicolumn{2}{@{}l}{\textbf{Panel B: Biased} $\downarrow$} & \cfPair & \cfPair & \cfPair & \cfPair & \cfPair & \cfPair \\
\midrule
Baseline & 1$\times$ & 83.73 & 80.27 & 100.00 & 98.00 & 57.80 & 49.60 & 87.73 & 82.93 & 82.32 & 77.70 & - & - \\
TF-CAG & 2$\times$ & 74.67 & 63.20 & 100.00 & 92.80 & 54.60 & 46.40 & 88.27 & 80.53 & 79.38 & 70.73 & - & - \\
VA-CAG & 2$\times$ & 61.33 & \textbf{36.93} & \textbf{94.40} & \textbf{72.80} & \textbf{51.80} & \textbf{25.20} & 65.07 & \textbf{32.53} & 68.15 & \textbf{41.87} & - & - \\
DeCAD (1x) & 1$\times$ & 73.07 & 63.33 & 99.80 & 97.20 & 56.80 & 48.20 & 81.60 & 75.60 & 77.82 & 71.08 & - & - \\
DeCAD+SDL & 2$\times$ & \textbf{52.93} & 45.07 & 99.60 & 97.60 & 53.40 & 42.20 & \textbf{63.33} & 54.27 & \textbf{67.32} & 59.78 & - & - \\
\bottomrule
\end{tabular*}
\end{table*}

\subsection{Stage-Dominance Latch (SDL)}
\label{sec:gate}
At deployment, \textbf{DeCAD+SDL} shares visual encoding between the student ($c$) and Self-VA ($p$) branches on a single backbone. At reach onset, SDL computes and latches a stage-initial prior-dominance score $\gamma\in[0,1]$ by linearly rescaling and clipping the ratio of mean prior-to-student translation norms. Holding $\gamma$ fixed throughout the approach prevents mid-reach acceleration by the student from prematurely diluting guidance.

When the visual prior aligns with the conditional heading at a smaller magnitude ($\norm{p_x} < \norm{c_x}$), amplifying $c_x - p_x$ causes pure forward acceleration without correcting direction. Let $\delta=c_x-p_x$, $u=c_x/\max(\norm{c_x},\epsilon)$, $d=\langle\delta,u\rangle$, and $[z]_+=\max(z,0)$. SDL decomposes the positive collinear component into a \emph{hesitation} term $h$ and a directional \emph{opposition} term $o$, suppressing $h$ while retaining a $\gamma$-weighted fraction of $o$:
\begin{align}
 h &= \min\big\{[d]_+,\, [\norm{c_x} - \norm{p_x}]_+\big\}, \nonumber \\
 o &= [d - h]_+, \qquad \delta_* = \delta - \big(h + (1 - \gamma) o\big) u.
 \label{eq:proj}
\end{align}
This projection preserves transverse steering and negative braking prior to norm bounding (Appendix~\ref{app:proof}). SDL adds a norm-bounded multiple of $\delta_*$ to $c_x$, tapers $\gamma$-gated wrist corrections to zero near contact, and clips the student's gripper command without amplification. Whenever any step in the conditional chunk predicts gripper closure, SDL latches to the unguided conditional pose until both physical finger width and predicted commands confirm stable reopening, at which point a new reach stage begins (Algorithm~\ref{alg:gate}, Appendix~\ref{app:sdl}).

\section{Experiments}
\label{sec:experiments}
\begin{table*}[!t]
\centering
\begin{minipage}[t]{\columnwidth}
\centering
\footnotesize
\setlength{\tabcolsep}{2.6pt}
\renewcommand{\arraystretch}{0.86}
\setlength{\aboverulesep}{2pt}
\setlength{\belowrulesep}{2pt}
\caption{Native LIBERO success (\%) and retention vs.\ Baseline (96.38\%, 800 episodes/policy; Appendix~\ref{app:settings}). Best modified/guided in \textbf{bold}.}\label{tab:native}
\begin{tabular*}{\linewidth}{@{\extracolsep{\fill}}lrrrrrr@{}}
\toprule
Method & Spa. & Obj. & Goal & L-10 & Avg. & Ret. \\
\midrule
Baseline & 99.00 & 97.00 & 97.50 & 92.00 & 96.38 & 100.00 \\
\midrule
TF-CAG ($\omega{=}3$) & 82.00 & 97.00 & 52.50 & 88.00 & 79.88 & 82.88 \\
VA-CAG ($\omega{=}3$) & 70.00 & 70.50 & 54.50 & 39.50 & 58.63 & 60.83 \\
\midrule
DeCAD (1x) & \textbf{98.00} & 97.50 & \textbf{95.50} & \textbf{94.00} & \textbf{96.25} & \textbf{99.87} \\
DeCAD+SDL & 96.50 & \textbf{98.50} & 94.50 & \textbf{94.00} & 95.88 & 99.48 \\
\bottomrule
\end{tabular*}
\end{minipage}%
\hfill
\begin{minipage}[t]{\columnwidth}
\centering
\caption{Matched supervision ablation (\%, 3,600 steps, same data order and seed). SR/Ret.: native LIBERO (800 ep.); FG-BS: core CF means (2,500 ep.).}\label{tab:matched_bc}
\scriptsize
\renewcommand{\arraystretch}{0.84}\setlength{\aboverulesep}{1.8pt}\setlength{\belowrulesep}{1.8pt}
\setlength{\tabcolsep}{1.0pt}
\begin{tabular*}{\linewidth}{@{\extracolsep{\fill}}lrrrrrr@{}}
\toprule
Policy & SR & Ret. & \cfG{FG$\uparrow$} & \cfS{FS$\uparrow$} & \cfG{BG$\downarrow$} & \cfS{BS$\downarrow$} \\
\midrule
OFT & \dcNativeBase & 100.00 & \dcBaseCoreGrd & \dcBaseCoreSuc & \dcBaseCoreBias & \dcBaseCoreBiasSuc \\
\midrule
BC only (1x) & \dcMBCNativeOne & 99.09 & \dcMBCCoreFGOne & \dcMBCCoreFSOne & 82.28 & 77.52 \\
Cond.\ only (1x) & \dcCondNativeOne & 99.74 & \dcCondCoreFGOne & \dcCondCoreFSOne & 82.22 & 78.22 \\
Raw clip.\ (1x) & \dcRawNativeOne & 98.05 & \dcRawCoreFGOne & \textbf{\dcRawCoreFSOne} & \textbf{77.82} & 71.67 \\
DeCAD (1x) & \textbf{\dcNativeStudent} & \textbf{\dcKeepStudent} & \textbf{\dcSoloCoreGrd} & \textbf{\dcSoloCoreSuc} & \textbf{\dcSoloCoreBias} & \textbf{\dcSoloCoreBiasSuc} \\
\midrule
BC only+SDL & \textbf{\dcMBCNativeSDL} & \textbf{100.78} & \dcMBCCoreFGSDL & \dcMBCCoreFSSDL & \dcMBCCoreBGSDL & \dcMBCCoreBSSDL \\
Cond.\ only+SDL & \dcCondNativeSDL & 99.35 & \dcCondCoreFGSDL & \dcCondCoreFSSDL & 77.67 & 71.65 \\
Raw clip.+SDL & \dcRawNativeSDL & 97.41 & \dcRawCoreFGSDL & \dcRawCoreFSSDL & \textbf{67.07} & 60.02 \\
DeCAD+SDL & \dcNativeG & \dcRetain & \textbf{\dcDualCoreGrd} & \textbf{\dcDualCoreSuc} & \dcDualCoreBias & \textbf{\dcDualCoreBiasSuc} \\
\bottomrule
\end{tabular*}
\end{minipage}%

\end{table*}

\begin{figure*}[t]
\centering
\includegraphics[width=0.76\textwidth]{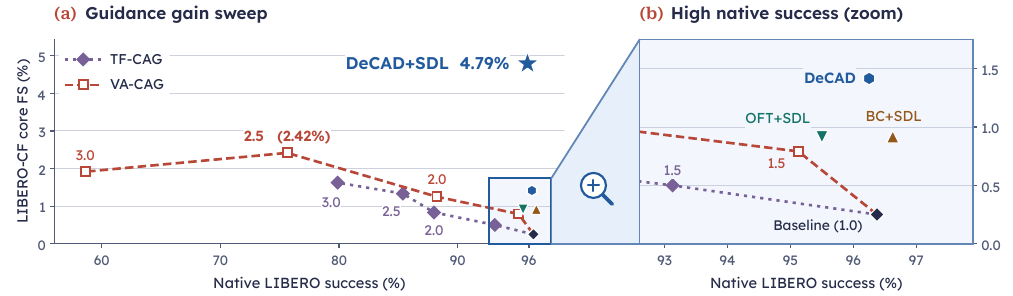}
\caption{\textbf{Native success vs.\ counterfactual completion.} (a) CAG gain sweeps ($\omega$) on development starts; star marks DeCAD+SDL. (b) Magnified view of the blue box (BC+SDL reference trained separately from Table~\ref{tab:matched_bc}).}
\label{fig:pareto}
\end{figure*}

\subsection{Evaluation Protocol}
\label{sec:setup}
We first evaluate the official OpenVLA-OFT LIBERO checkpoint (OFT) \citep{oft} and reproduce TF-CAG and VA-CAG \citep{cag} locally at $\omega=3$ unless specified. We pair episodes by task, prompt and simulator start. The new basket-placement tasks probe instruction changes beyond these benchmark tasks. A separate experiment transfers SDL to $\pi_0$-LIBERO.

\paragraph{Metrics and protocol.}
LIBERO-CF scores instructed-object contact (FG) and task completion (FS) alongside familiar-task grounding/success (BG/BS; non-exclusive) across \dcTasks{} tasks and 50 starts/task (\dcDataCount{} episodes/policy; Table~\ref{tab:cf_main}). Core averages weight Spatial, Object, Long, and OOD equally (50 tasks, 2,500 episodes); Focused removes the distractor and is reported separately. Native success (SR) averages four LIBERO suites (\dcNativeCount{} episodes), with retention normalized to each backbone's baseline SR. We selected SDL on starts 0-19 and froze it before evaluating held-out starts 20-49 (Appendix~\ref{app:settings}). All $p$-values are unadjusted (two-sided on cloned states, one-sided on episode outcomes): McNemar's test uses episode pairs, while Wilcoxon signed-rank and paired $t$-tests use task rates. Core contrasts additionally report 95\% BCa bootstrap intervals (10,000 stratified task resamples, seed 7).

\subsection{Completion and Native Manipulation}
\label{sec:main_results}
DeCAD+SDL more than doubles core FS over VA-CAG (\dcDualCoreSuc\% vs.\ \dcVACoreSuc\%, Table~\ref{tab:cf_main}), a gain of \dcGainSuc\% with a 95\% BCa interval of $[0.70,6.07]\%$ (ranging from $1.58\%$ to $2.80\%$ across single-task leave-one-out checks; Appendix~\ref{app:overlap}). The FG difference is smaller ($+0.65\%$, 95\% interval $[-3.75,6.07]\%$), showing that DeCAD+SDL mainly improves how often redirected reaches end in task completion rather than just increasing target contact.

Native success stays close to OFT (\dcNativeG\% vs.\ \dcNativeBase\%, Table~\ref{tab:native}), whereas VA-CAG drops sharply, especially on long-horizon LIBERO-10 (94.00\% vs.\ 39.50\%, Figure~\ref{fig:diag}(c)). Across 800 paired trials, DeCAD+SDL succeeds where VA-CAG fails 308 times versus 10 times in the reverse direction. VA-CAG's lower core BS (41.87\% vs.\ 59.78\%) coincides with a \dcNativeGainVA\% drop in native success, indicating that its lower biased completion largely reflects lost grasp dexterity rather than selective debiasing.

\begin{table}[t]
\centering
\caption{Eight-step reaches from \dcAuditSepStates{} separable states (Conditional: frozen OFT; Pseudo-label: $y$, Eq.~\eqref{eq:target}). $\Delta\cos$ and Net (cm): target minus familiar alignment/approach; Win, Pull, OOB (\%).}
\label{tab:pseudo_audit_main}
\footnotesize
\renewcommand{\arraystretch}{0.86}
\setlength{\aboverulesep}{2pt}
\setlength{\belowrulesep}{2pt}
\setlength{\tabcolsep}{2pt}
\begin{tabular*}{\linewidth}{@{\extracolsep{\fill}}lrrrrr@{}}
\toprule
Branch & $\Delta\cos$ & Net & Win & Pull & OOB \\
\midrule
\dcAuditMainPrior
\dcAuditMainCond
\dcAuditMainRaw
\dcAuditMainPseudo
\dcAuditMainStudent
\bottomrule
\end{tabular*}
\end{table}

\begin{table*}[t]
\centering
\scriptsize
\renewcommand{\arraystretch}{0.86}
\setlength{\aboverulesep}{1.8pt}
\setlength{\belowrulesep}{1.8pt}
\setlength{\tabcolsep}{1.5pt}
\caption{Single-factor leave-one-out ablations of SDL on the same frozen student (\%, 1,700 episodes per variant). Each row removes one controller mechanism. Native Goal is evaluated on starts 0-19; BG/BS and paired $p$-values appear in Appendix~\ref{app:overlap}.}\label{tab:ablate}
\begin{tabular*}{\textwidth}{@{\extracolsep{\fill}}lrrrrrrrrrrrrr@{}}
\toprule
 & \multicolumn{5}{c}{Dev (starts 0-19)} & \multicolumn{4}{c}{Held-out (starts 20-49)} & \multicolumn{4}{c}{Full (starts 0-49)} \\
\cmidrule(lr){2-6}\cmidrule(lr){7-10}\cmidrule(l){11-14}
 & Goal & \multicolumn{2}{c}{CF-Spatial} & \multicolumn{2}{c}{CF-OOD} & \multicolumn{2}{c}{CF-Spatial} & \multicolumn{2}{c}{CF-OOD} & \multicolumn{2}{c}{CF-Spatial} & \multicolumn{2}{c}{CF-OOD} \\
\cmidrule(lr){2-2}\cmidrule(lr){3-4}\cmidrule(lr){5-6}\cmidrule(lr){7-8}\cmidrule(lr){9-10}\cmidrule(lr){11-12}\cmidrule(l){13-14}
Controller & SR$\uparrow$ & \cfG{FG$\uparrow$} & \cfS{FS$\uparrow$} & \cfG{FG$\uparrow$} & \cfS{FS$\uparrow$} & \cfG{FG$\uparrow$} & \cfS{FS$\uparrow$} & \cfG{FG$\uparrow$} & \cfS{FS$\uparrow$} & \cfG{FG$\uparrow$} & \cfS{FS$\uparrow$} & \cfG{FG$\uparrow$} & \cfS{FS$\uparrow$} \\
\midrule
DeCAD+SDL & 94.50 & 36.67 & \textbf{14.33} & \textbf{9.67} & \textbf{4.33} & 34.44 & \textbf{14.00} & \textbf{10.00} & \textbf{3.78} & 35.33 & \textbf{14.13} & \textbf{9.87} & \textbf{4.00} \\
No stage latch & \dcLooNoLatchGoal & \textbf{41.67} & \textbf{14.33} & \textbf{9.67} & 2.00 & \textbf{39.78} & 13.56 & 8.89 & 3.33 & \textbf{\dcLooNoLatchSpaFG} & \dcLooNoLatchSpaFS & 9.20 & \dcLooNoLatchOodFS \\
No wrist & \textbf{\dcLooNoWristGoal} & 31.33 & 13.33 & 9.00 & 2.33 & 29.56 & 12.22 & 9.56 & \textbf{3.78} & \dcLooNoWristSpaFG & \dcLooNoWristSpaFS & 9.33 & 3.20 \\
No projection & \dcLooNoProjGoal & 35.33 & 13.00 & 9.33 & 3.67 & 34.00 & 13.56 & 9.33 & 2.89 & \dcLooNoProjSpaFG & \dcLooNoProjSpaFS & 9.33 & 3.20 \\
No gripper latch & 94.50 & 37.00 & \textbf{14.33} & \textbf{9.67} & \textbf{4.33} & 34.44 & 13.56 & 9.78 & \textbf{3.78} & 35.47 & 13.87 & 9.73 & \textbf{4.00} \\
\bottomrule
\end{tabular*}
\end{table*}

\begin{table*}[t]
\centering
\footnotesize
\renewcommand{\arraystretch}{0.86}
\setlength{\aboverulesep}{2pt}
\setlength{\belowrulesep}{2pt}
\caption{Held-out initial-state evaluation (starts 20-49, 30 starts/task; excluded from selection; \%). One-sided paired $p$-values compare DeCAD+SDL vs.\ VA-CAG on FS (unadjusted).}\label{tab:heldout}
\begin{tabular}{@{}lrrrrrrrrrr@{}}
\toprule
 & & \multicolumn{2}{c}{VA-CAG} & \multicolumn{2}{c}{DeCAD (1x)} & \multicolumn{2}{c}{DeCAD+SDL} & \multicolumn{3}{c}{DeCAD+SDL vs.\ VA-CAG (\cfTag{cfSuccess}{\,FS\,} $p$-val)} \\
\cmidrule(lr){3-4}\cmidrule(lr){5-6}\cmidrule(lr){7-8}\cmidrule(l){9-11}
Suite & Pairs & \cfG{FG$\uparrow$} & \cfS{FS$\uparrow$} & \cfG{FG$\uparrow$} & \cfS{FS$\uparrow$} & \cfG{FG$\uparrow$} & \cfS{FS$\uparrow$} & McNemar & Wilcoxon & Paired $t$ \\
\midrule
Spatial & 450 & 28.00 & 8.89 & 15.33 & 4.44 & 34.44 & 14.00 & $7.01\cdot10^{-4}$ & 0.1250 & 0.1011 \\
Object & 300 & 2.67 & 0.00 & 0.67 & 0.00 & 1.33 & 0.00 & 1.0000 & 1.0000 & 1.0000 \\
Long & 300 & 17.33 & 0.00 & 10.33 & 0.00 & 16.67 & 0.67 & 0.2500 & 0.2500 & 0.0839 \\
OOD & 450 & 13.56 & 0.67 & 3.33 & 0.00 & 10.00 & 3.78 & $6.56\cdot10^{-4}$ & 0.6250 & 0.2010 \\
\midrule
Core Avg. & 1500 & 15.39 & 2.39 & 7.42 & 1.11 & 15.61 & 4.61 & - & - & - \\
\midrule
Focused & 450 & 48.00 & 14.22 & 41.78 & 16.22 & 55.33 & 27.78 & $5.84\cdot10^{-14}$ & 0.0039 & 0.0045 \\
\bottomrule
\end{tabular}
\end{table*}

\subsection{Directional Accuracy of Distillation Targets}
\label{sec:audit}
Demonstrations specify actions only for the original task. To test the edited targets directly, we execute one chunk per branch from identical states sampled along OFT rollouts (Appendix~\ref{app:geometry}). Over eight steps, we measure the reduction in end-effector distance to each object's initial position. A \emph{Win} requires positive approach to the requested object exceeding approach to the familiar one. A \emph{Pull} reverses their roles. Net approach is the difference between the two reductions (requested minus familiar).

\paragraph{Paired reaches.}
We focus on \dcAuditSepStates{} states across \dcAuditSepTasks{} tasks with separable directions (cosine $<\dcAuditCosCut$, target distance $>\dcAuditDistCut$\,cm). Relative to frozen OFT, $y$ raises Win by \dcAuditSepWinGainState\% and reduces Pull by \dcAuditSepPullDropState\% (Table~\ref{tab:pseudo_audit_main}). Under equal task weighting, Win rises by \dcAuditSepWinGainTask\% ($p=\dcAuditSepWinWil$), Pull drops by \dcAuditSepPullDropTask\% ($p=\dcAuditSepPullWil$), and net approach improves by \dcAuditSepNetGainTask\,cm ($p=\dcAuditSepNetWil$, two-sided unadjusted Wilcoxon; Appendix~\ref{app:geometry}). These gains come from both stronger approach toward the requested target and less drift toward the familiar distractor; bounding keeps raw guidance's Win rate while eliminating gripper overflow. Still, $y$ pulls toward the familiar object on \dcAuditSepPullPseudo\% of separable reaches (mean net approach $\dcAuditSepNetPseudo$\,cm). On \dcAuditNative{} native states, $y$ improves target approach by \dcAuditNativeDelta\,cm over OFT ($p=\dcAuditNativeWil$) with no table or joint-limit violations.

\paragraph{Dependence on teacher response.}
Across all \dcAuditDistinct{} states with distinct objects, Win gains grow with the frozen teacher's response $\norm{c-p}$ (\dcAuditQuartiles{}\% by quartile, Table~\ref{tab:pseudo_quartiles}). In the top CF-Spatial quartile, Win rises from \dcAuditSpaQFourCond\% to \dcAuditSpaQFourPseudo\%. On separable CF-Object states the mean response is only \dcAuditObjResp{} versus \dcAuditSpaResp{} on CF-Spatial, and all five branches have a Win rate of \dcAuditObjWin\%.

\paragraph{Student alignment and closed-loop execution.}
The single-pass student wins \dcAuditStudentWin\% of separable reaches, between OFT and $y$. We subtract OFT's end-effector displacement from the student and target displacements. The two residuals have mean cosine \dcAuditResCos{}.

Executing $y$ during open reaches and OFT otherwise yields \dcAuditTeacherFG\% FG and \dcAuditTeacherFS\% FS across Spatial, OOD, and Focused, up \dcAuditTeacherGainFG\% and \dcAuditTeacherGainFS\% over OFT. This online teacher achieves higher FS than VA-CAG on Spatial and Focused (Appendix~\ref{app:closed}). DeCAD (1x) retains \dcAuditFracFG\% and \dcAuditFracFS\% of the teacher's FG and FS rates, while DeCAD+SDL exceeds its FS on Spatial and OOD.

\subsection{Matched Supervision Ablation}
\label{sec:matched}
To isolate what drives distillation gains, we train three matched controls under the exact same data order, trainable layers, schedule, step count (\dcSteps{}), and seed (Table~\ref{tab:matched_bc}): \emph{BC only} ($\lambda_{\mathrm{CAD}}{=}0$), \emph{Cond.\ only} (distilling frozen OFT's edited prediction $c$ without subtracting the prior), and \emph{Raw clipped} (distilling raw CAG clipped only to $[-1,1]^6\times[0,1]$, without per-axis $\ell_2$ bounds or gripper anchoring).

With SDL fixed, DeCAD beats both BC only ($+\dcMatchedFS\%$ FS, $+\dcMatchedFG\%$ FG) and Cond.\ only ($+3.68\%$ FS, $+7.68\%$ FG) on all three unadjusted two-sided tests ($p\le 0.024$; Appendix~\ref{app:matched}), showing that counterfactual guidance rather than extra edited-prompt updates drives the gain. Relative to Raw clipped, DeCAD yields similar core FG/FS ($+0.27\% / +0.13\%$ with SDL, n.s.), but significantly raises native LIBERO SR by $+\dcRawNativeGapOne\%$ at 1x and $+\dcRawNativeGapSDL\%$ with SDL (all three two-sided tests $p<0.04$, mainly protecting LIBERO-10: $94.00\%$ vs.\ $89.50\%$ at 1x and $88.00\%$ with SDL) while eliminating gripper flips ($0.00\%$ vs.\ $0.12\%$). This contrast measures the joint effect of per-axis $\ell_2$ bounds and gripper anchoring on one training seed. Without SDL, DeCAD beats BC only by $+\dcMatchedSoloFG\%$ FG and $+\dcMatchedFiveFS\%$ five-suite FS (all $p<0.05$; core FS $+\dcMatchedSoloFS\%$, Wilcoxon $p=\dcMatchedWil$).

\paragraph{Gradient alignment during training.}
Both terms in Eq.~\eqref{eq:loss} update shared weights. Across \dcProbeTotal{} gradient probes sampled every 100 steps during matched BC training, the cosine similarity between imitation and distillation gradients was negative in \dcProbeNegative{} probes and averaged $\dcMBCGradCos$ (Appendix~\ref{app:matched}). Despite these local gradient conflicts, joint optimization yields consistent closed-loop gains when paired with SDL. In a separate single-pass sweep, doubling $\lambda_{\mathrm{CAD}}$ from \dcLossWeight{} to 3.0 left Spatial and OOD FS unchanged on development starts.

\subsection{DeCAD+SDL Surpasses Tuned CAG on Core FS}
\label{sec:gain}
We swept five gains per CAG variant on 1,000 core development and 800 native episodes (Figure~\ref{fig:pareto}). At $\geq95\%$ retention, TF-CAG and VA-CAG peaked at $\omega=1.5$ (0.50\% and 0.79\% FS). At $\geq90\%$, both peaked at $\omega=2$ (0.83\% and 1.25\%). The best CAG setting overall was VA-CAG at $\omega=2.5$ with 2.42\% FS and 78.47\% retention. DeCAD+SDL reached 4.79\% FS at \dcRetain\% retention.

We retested VA-CAG at the best setting satisfying the 90\% retention constraint ($\omega{=}2$) on all 50 starts. Core FS reached 1.42\% versus \dcDualCoreSuc\% for DeCAD+SDL. On held-out starts, the gap was 3.08\% (Wilcoxon $p=0.0098$, paired $t$ $p=0.0166$, Table~\ref{tab:matched_tests}).

\subsection{Controller Ablations}
\label{sec:ablation}
Table~\ref{tab:ablate} reports single-factor leave-one-out ablations of SDL on the frozen student across dev (0-19), held-out (20-49), and full (0-49) starts (BG/BS and $p$-values in Appendix~\ref{app:overlap}). Removing \emph{bounded wrist alignment} (No wrist) causes the largest drop: on starts 0-49, Spatial FG falls $5.07\%$ and FS falls $1.47\%$ (all three unadjusted one-sided $p<0.05$), while OOD BS rebounds $+4.00\%$ (to \dcLooNoWristOodBS\%, two-sided Wilcoxon $p=0.0049$). By contrast, \emph{stage latching} acts as a trade-off regulator rather than a Spatial FG driver: removing it raises Spatial FG on dev ($+5.00\%$), held-out ($+5.33\%$), and full starts ($+5.20\%$, two-sided McNemar $p=3.75\times 10^{-6}$), but lowers native Goal SR by $2.00\%$ (to \dcLooNoLatchGoal\%) and raises OOD BS ($+2.67\%$ full, $+5.33\%$ dev). All OOD FS differences occur on Task 05 (cup). \emph{Decomposed projection} gives mild, consistent stabilization ($-0.80\%$ Spatial FG/FS when removed), while removing \emph{gripper-reopening hysteresis} (keeping per-chunk closure anchoring) has near-zero marginal effect. (On dev starts, isotropic guidance without these safeguards drops Goal SR to $76.50\%$.)

\begin{table*}[!t]
\centering\footnotesize\renewcommand{\arraystretch}{0.86}\setlength{\aboverulesep}{2pt}\setlength{\belowrulesep}{2pt}
\caption{OpenVLA-OFT inference on one RTX 4090 D (batch 1, 200 eight-action chunks; ms/chunk, actions/s, $10^9$ B). Dual-7B VA-CAG OOMs on one GPU; its row sums isolated branches without IPC.}\label{tab:efficiency}
\setlength{\tabcolsep}{2pt}
\begin{tabular*}{\textwidth}{@{\extracolsep{\fill}}lrrrrrr@{}}
\toprule
Policy & Vision & Decoder (cond./prior) & Wall time $\pm$ SD & P50 / P95 & Hz$\uparrow$ & Static / peak GB \\
\midrule
OFT & 124.43 & 82.42 / - & $\dcWallBase\pm9.74$ & 206.88 / 213.39 & 38.61 & 15.47 / \dcMemSolo \\
TF-CAG & 112.95 & 82.25 / 82.10 & $\dcWallTF\pm12.22$ & 274.30 / 305.06 & 28.80 & 15.47 / \dcMemSolo \\
VA-CAG (serial estimate) & 233.48 & 82.44 / 81.68 & $\dcWallVAEst\pm10.37$ & 398.10 / 406.55 & 20.09 & 30.93 / \dcMemVAEst \\
\midrule
DeCAD (1x) & 109.83 & 81.94 / - & $\dcWallSolo\pm2.94$ & 191.33 / 196.93 & \textbf{\dcHzSolo} & 15.50 / \dcMemSolo \\
DeCAD+SDL & 110.66 & 84.77 / 110.98 & $\dcWallSDL\pm16.12$ & 303.10 / 333.44 & \dcHzSDL & 15.52 / \dcMemSDL \\
\bottomrule
\end{tabular*}
\end{table*}

\begin{table*}[!t]
\centering\footnotesize\renewcommand{\arraystretch}{0.86}\setlength{\aboverulesep}{2pt}\setlength{\belowrulesep}{2pt}
\caption{Zero-shot SDL transfer to official $\pi_0$-LIBERO (JAX BF16, shared flow noise; \dcNativeCount{} native / 600 CF episodes, \%; latency excludes network/sim).}\label{tab:pi0}
\setlength{\tabcolsep}{2pt}
\begin{tabular*}{\textwidth}{@{\extracolsep{\fill}}lrrrrrrrrrr@{}}
\toprule
& \multicolumn{2}{c}{Native} & \multicolumn{3}{c}{CF-Spatial} & \multicolumn{3}{c}{CF-OOD} & \multicolumn{2}{c}{Inference} \\
\cmidrule(lr){2-3}\cmidrule(lr){4-6}\cmidrule(lr){7-9}\cmidrule(l){10-11}
Policy & SR$\uparrow$ & Ret.$\uparrow$ & \cfG{FG$\uparrow$} & \cfS{FS$\uparrow$} & \cfG{BG$\downarrow$} & \cfG{FG$\uparrow$} & \cfS{FS$\uparrow$} & \cfG{BG$\downarrow$} & ms $\pm$ SD & GB \\
\midrule
$\pi_0$ base & \textbf{\dcPiBaseNat} & \textbf{100.00} & 71.67 & \dcPiBaseSpFS & 38.00 & 16.00 & 1.33 & 76.00 & $105.91\pm9.75$ & 7.00 \\
$\pi_0$+TF-CAG ($\omega{=}2.5$) & \dcPiTFNat & 21.44 & \textbf{75.67} & \dcPiTFSpFS & \textbf{25.33} & \textbf{18.33} & \textbf{2.33} & \textbf{74.00} & $200.35\pm12.16$ & 7.00 \\
$\pi_0$+SDL & \dcPiSDLNat & \dcPiSDLRet & 73.00 & \textbf{\dcPiSDLSpFS} & 33.00 & 13.67 & 2.00 & \textbf{74.00} & $203.91\pm13.53$ & 7.00 \\
\bottomrule
\end{tabular*}
\end{table*}

\paragraph{Guidance strength across suites.}
During the open phase, SDL applies full gain on \dcGateMax\% of calls on OOD and \dcGoalFull\% on native Goal, latching a mean onset ratio of \dcShiftStage{} on OOD versus \dcShiftRp{} when recomputed per call.

\subsection{Held-Out Starts and New Tasks}
\label{sec:sensitivity}
On held-out starts, core FS rises from \dcVAHeldSuc\% with VA-CAG to \dcDualHeldSuc\% with DeCAD+SDL at comparable FG (Table~\ref{tab:heldout}). CF-Focused shows the clearest task-level gain (27.78\% vs.\ 14.22\% FS, Wilcoxon $p=0.0039$), whereas Spatial and OOD gains reach significance under episode-level McNemar tests due to cross-task variation. Over 50 starts, all \dcOodWins{} OOD completions occur on a single cup-grasping task; omitting that task keeps a 1.58\% core advantage while reversing the OOD comparison (Appendix~\ref{app:overlap}).

\paragraph{Instruction overlap.}
Filtering out prompts that match candidate edits leaves zero Object tasks and five Spatial tasks. On these five tasks, DeCAD+SDL trails VA-CAG by 1.60\% in FS, with all 47 completions concentrated in one task (Appendix~\ref{app:overlap}). Across the three remaining core suites on held-out starts, distillation adds 5.58\% in FS at fixed SDL (task-level $p > 0.05$, Table~\ref{tab:matched_tests}); exact-string filtering removes prompt overlap while keeping familiar visual layouts.

\paragraph{Unseen-task counterfactuals.}
On ten newly constructed basket-placement tasks (Table~\ref{tab:unseen_cf}), DeCAD+SDL improves FG by \dcUnseenGain\% over OFT and \dcUnseenGainBC\% over matched BC+SDL. These grounding gains are significant at the episode level (descriptive under shared starts; task-level $p\geq\dcUnseenTaskBound$, Appendix~\ref{app:new}). No policy achieves bidirectional completion from the same start (\dcUnseenPairs{} pairs), and while DeCAD+SDL reaches \dcUnseenCatCCOne\% FG on the first region swap, all policies record 0\% FS on region swaps, novel combinations, and dual instances, leaving overall FS matched to OFT (\dcUnseenFS\%) on this basket-placement suite.

\subsection{Deployment Cost}
\label{sec:cost}
Timed on recorded LIBERO validation frames (Table~\ref{tab:efficiency}), DeCAD (1x) runs at \dcHzSolo{} actions/s (\dcMemSolo{}\,GB peak). Sharing features and weights, DeCAD+SDL adds only \dcPeakDelta{}\,GB over OFT and runs at \dcWallSDL{}\,ms/chunk (\dcHzSDL{} actions/s, \dcTFOverhead{}\,ms above TF-CAG). By contrast, dual-7B VA-CAG exceeds 24\,GB VRAM (\dcWallVAEst{}\,ms and \dcMemVAEst{}\,GB summed in isolation; \dcVAParallel{}\,ms ideal two-GPU lower bound excluding IPC, Appendix~\ref{app:transfer}).

\subsection{Zero-Shot SDL Transfer to \texorpdfstring{$\pi_0$}{pi0}}
\label{sec:transfer}
We transfer SDL alone to the official $\pi_0$-LIBERO flow policy \citep{piZero} without retraining or retuning, evaluating \dcNativeCount{} native and 600 counterfactual episodes with shared $50\times32$ flow noise and SDL applied to the five executed actions before replanning (Table~\ref{tab:pi0}, Appendix~\ref{app:transfer}). TF-CAG raises CF-Spatial contact (71.67\% to 75.67\%) but degrades completion (\dcPiBaseSpFS\% to \dcPiTFSpFS\%) and native success (\dcPiBaseNat\% to \dcPiTFNat\%; all three tests significant), mirroring OpenVLA-OFT. In contrast, SDL lifts CF-Spatial FS to \dcPiSDLSpFS\% ($+\dcPiSDLGain\%$ over base: McNemar $p=\dcPiSpMc$, Wilcoxon $p=\dcPiSpWil$, paired $t$ $p=\dcPiSpT$; $+\dcPiSDLGainTF\%$ over TF-CAG) while lowering CF-Spatial BG by 5.00\% (all $p<0.05$; CF-OOD FS differences are non-significant). Native success reaches \dcPiSDLNat\% (\dcPiSDLRet\% retention; losses mainly in Goal at \dcPiGoal\% and Long at \dcPiLong\%), adding only \dcPiSDLOverhead{}\,ms/chunk over TF-CAG at identical 7.00\,GB JAX peak memory.

\section{Conclusion and Limitations}
\label{sec:end}
We presented DeCAD and SDL to resolve the debiasing-manipulation conflict in VLAs. Distilling bounded open-gripper counterfactual targets from a same-backbone prior into a single-pass student and decoupling test-time pose control more than doubles core LIBERO-CF completion over VA-CAG at \dcRetain\% native retention. Matched supervision controls isolate the roles of counterfactual targets and target bounding, while zero-shot SDL transfer improves $\pi_0$-LIBERO spatial completion without retraining, showing that both learned semantic responsiveness and phase-aware control matter.

\paragraph{Limitations.}
First, pseudo-labels inherit the frozen teacher's visual-binding limits: pull toward familiar objects persists on separable reaches, and CF-Object remains unsolved. Second, all policies score 0.00\% FS on CF-Object, region swaps, novel combinations, and dual-instance tasks (\dcUnseenPairs{} bidirectional basket-placement completions), separating motion-control gains from object-grounding limits. Third, distillation uses one seed and timing excludes network/simulator overhead, leaving multi-seed variance and physical deployment for future work.\label{body:last}

\clearpage
\section*{Impact Statement}
Better instruction following could reduce unintended object manipulation in assistive robotics. In our experiments a policy can still complete a familiar but unrequested action even when average instructed success improves. Treating a touch as evidence of intent could therefore overstate reliability. The gripper envelope and command bounds do not certify safe contact. Deployment around people would require independent monitoring, stop mechanisms, and evaluation of ambiguous requests and novel objects.

\section*{AI Use Statement}
OpenAI Codex assisted with implementing and debugging experimental and analysis code, organizing the literature, drafting the manuscript and mathematical arguments, and producing plotting and verification scripts. Automated checks compared reported results with archived rollout records and acceptance files, checked cited metadata against bibliographic records, and tested the typeset document. The experimental outcomes come from simulator records. The authors are responsible for reviewing the code, arguments, references, and all claims before submission.

\bibliography{references}
\bibliographystyle{icml2027}
\clearpage
\onecolumn
\appendix
\raggedbottom
\newenvironment{suppTable}{\par\medskip\noindent\begin{minipage}{\linewidth}\captionsetup{type=table}\centering\small\renewcommand{\arraystretch}{1.07}}{\end{minipage}\par\medskip}
\section{Action Bounds and Training Details}
\label{app:proof}
\begin{proof}[Proof of Theorem~\ref{thm:affine}]
Subtracting the right side of Eq.~\eqref{eq:aff} from the left gives $(AW-WA)(c-p)$. If $AW=WA$, the difference vanishes. Conversely, taking $c-p$ to be each standard basis vector shows that every column of $AW-WA$ must be zero. This argument applies independently to each chunk step before nonlinear clipping.
\end{proof}

\paragraph{Translation projection.}
When $\norm{c_x}\geq\epsilon=10^{-6}$, write $\delta=\delta_\perp+du$, with $\delta_\perp$ orthogonal to the unit vector $u$ of Eq.~\eqref{eq:proj}. For $d\leq0$, both $h$ and $o$ vanish. For $d>0$, $0\leq h\leq d$ and $o=d-h$. The projected residual therefore satisfies
\[
 \delta_*=\delta_\perp+\big(\min(d,0)+\gamma o\big)u,\qquad
 \norm{\delta_*}^2=\norm{\delta_\perp}^2+\big(\min(d,0)+\gamma o\big)^2\leq\norm{\delta}^2 .
\]
The transverse component is preserved before bounding. Equation~\eqref{eq:cap} subsequently limits the added translation and rotation norms to $a_t$ and $a_{\mathrm{rot}}\gamma s_t$, respectively. These bounds apply in normalized command space. A lateral correction can still increase speed.

\paragraph{Gripper commands.}
For opposite binary signs $c_q=-p_q\in\{-1,1\}$, extrapolation gives $(2\omega-1)c_q$. With $\omega=3$, the magnitude reaches $\dcGripExtreme$. In the 800 native episodes per policy, \dcGripOobStepTF\% of TF-CAG steps and \dcGripOobStepVA\% of VA-CAG steps exceeded the binary range before clipping. DeCAD and SDL clip the continuous conditional command to $[0,1]$ before binarization and sign inversion.

\subsection{Training and model selection}
\label{app:settings}
Table~\ref{tab:hyp} summarizes the two training stages. Both models use OpenVLA-OFT action statistics. We freeze Self-VA before constructing counterfactual targets. The student and its matched controls share the same trainable layers, data order, optimization schedule and seed.

\begin{suppTable}
\caption{Training supervision and trainable parameters. The student uses a frozen action head.}
\label{tab:hyp}
\begin{tabular*}{\linewidth}{@{\extracolsep{\fill}}lllr@{}}
\toprule
Model & Supervision & Trainable parameters & Updates \\
\midrule
Self-VA & Demonstrations with empty prompts & Attention LoRA and final head projection & \dcPriorSteps \\
DeCAD & Demonstrations and counterfactual targets & Upper-layer attention LoRA & \dcSteps \\
\bottomrule
\end{tabular*}
\end{suppTable}
We selected SDL on starts 0-19, requiring at least 92\% native Goal success, 33\% CF-Spatial FG and 9.5\% CF-OOD FG. We compared grounding against OFT and an earlier student, then fixed the controller across suites for starts 20-49. SDL receives no task-success signal.

\subsection{Gradient measurements and loss weighting}
\label{app:matched}
At zero auxiliary weight, we still run the edited forward pass to preserve the sequence of random draws. The optimizer receives only the BC gradient. Every 100 steps we average each loss gradient across workers before computing their cosine over all trainable adapters. The mean norm ratio $\norm{g_{\mathrm{CAD}}}/\norm{g_{\mathrm{BC}}}$ is \dcMBCGradRatio{} before weighting. A negative cosine indicates local conflict under a small gradient step but does not determine the effect of an AdamW update.

For $\lambda_{\mathrm{CAD}}\in\{0,0.5,1.5,3.0\}$, single-pass Spatial FS on development starts is $1.00$, $3.33$, $5.33$ and $5.33\%$, respectively. OOD FS is $0.00$, $0.00$, $0.33$ and $0.33\%$. These results do not establish a unique optimum.

\paragraph{Matched supervision audit and two-sided tests.}
Across 3,600 training steps (222,515 valid steps), \emph{Raw clipped} targets exhibit $1.270\%$ strict gripper zero-crossings and $0.119\%$ command flips ($24.955\%$ gripper edits), whereas DeCAD and \emph{Cond.\ only} eliminate both ($0.000\%$). On 800 paired native LIBERO episodes, DeCAD outperforms Raw clipped by $+1.750\%$ at 1x (24/10 wins/losses; two-sided unadjusted McNemar/Wilcoxon/paired $t$: $p=0.0243 / 0.0346 / 0.0249$) and $+2.000\%$ with SDL (24/8; $p=0.0070 / 0.0382 / 0.0306$), with the largest protection on LIBERO-10 ($94.00\%$ vs.\ $89.50\%$ at 1x and $88.00\%$ with SDL). Relative to Cond.\ only+SDL, DeCAD+SDL improves core FG by $+7.683\%$ ($p=3.90\times 10^{-33} / 0.00245 / 0.00391$) and core FS by $+3.683\%$ ($p=3.05\times 10^{-27} / 0.00391 / 0.0241$; all two-sided, unadjusted).

\clearpage
\section{Controller Implementation}
\label{app:sdl}
Algorithm~\ref{alg:gate} details the controller in Section~\ref{sec:gate}. Here $c$ is the distilled student chunk and $p$ is the Self-VA prediction. We keep separate controller states for concurrent rollouts.

\begin{algorithm}[H]
\caption{Stage-Dominance Latch (SDL) per Rollout}
\label{alg:gate}
\small
\begin{algorithmic}[1]
\REQUIRE Initial width $w$, incoming chunks $c,p$ and widths
\STATE $w_0 \gets w$, $t,j \gets 0,0$, \texttt{locked} $\gets$ false
\FOR{each new $(c,p,w)$}
\STATE $q' \gets \clip_{[0,1]}(c_q)$
\IF{$\min_i c_{q,i} \le \tau_{\mathrm{close}}$} \STATE \texttt{locked} $\gets$ true \ENDIF
\IF{\texttt{locked}}
\STATE $j \gets j + 1$ \textbf{if} ($w \ge \rho_w w_0$ and $\min_i c_{q,i} > \tau_{\mathrm{open}}$) \textbf{else} $0$
\IF{$j < k_{\mathrm{reopen}}$} \STATE \textbf{emit} $(c_x,c_r,q')$, \textbf{continue} \ENDIF
\STATE \texttt{locked} $\gets$ false, $t \gets 0$, $j \gets 0$, reset $r_0$
\ENDIF
\IF{$t = 0$} \STATE Compute and latch $r_0, \gamma$ via Eq.~\eqref{eq:gamma} \ENDIF
\STATE Project $\delta_*$ via Eq.~\eqref{eq:proj} and compute $(\omega_t, a_t, s_t)$ via Eq.~\eqref{eq:schedule}
\STATE Update $(x', r')$ via Eq.~\eqref{eq:pose}; $t \gets t + 1$; \textbf{emit} $(x', r', q')$
\ENDFOR
\end{algorithmic}
\end{algorithm}

\paragraph{Stage onset.}
When the gripper reopens for $k_{\mathrm{reopen}}$ consecutive chunks, the stage clock resets. At $t=0$ we measure the relative speed of the prior and student, then hold $\gamma$ fixed until the next stage.
\begin{equation}
 r_0=\frac{\avg_i \norm{p_{x,i}}}{\max\{\avg_i \norm{c_{x,i}},\,\epsilon_c\}},\qquad
 \gamma=\clip_{[0,1]}\!\left(\frac{r_0-r_{\mathrm{low}}}{r_{\mathrm{high}}-r_{\mathrm{low}}}\right).
 \label{eq:gamma}
\end{equation}
\paragraph{Translation and wrist schedule.}
The gain, translation cap and wrist weight $(\omega_t,a_t,s_t)$ follow two endpoint settings
\begin{equation}
 L=(\omega_{\mathrm{free}}(\gamma),a_{\mathrm{free}},1),\qquad
 H=(\omega_{\mathrm{tail}}(\gamma),a_{\mathrm{tail}}(\gamma),0).
 \label{eq:schedule}
\end{equation}
The two gains and the tail cap vary linearly with $\gamma$. SDL uses $L$ for the first $k_{\mathrm{free}}$ chunks, interpolates linearly to $H$ over $k_{\mathrm{ramp}}$ chunks and then holds $H$. At each step we apply
\begin{align}
 x' &= c_x+B_{a_t}\big((\omega_t-1)\delta_*\big),\nonumber\\
 r' &= c_r+B_{a_{\mathrm{rot}}\gamma s_t}\big(\beta_{\mathrm{rot}}\gamma s_t(\omega_t-1)(c_r-p_r)\big).
 \label{eq:pose}
\end{align}
The wrist correction vanishes when $\gamma=0$ or $s_t=0$. At the first predicted closure, SDL suspends both corrections for the entire chunk, including steps before the predicted closure.

\clearpage
\section{Validation of Counterfactual Targets}
\label{app:cache}
\paragraph{Training cache.}
The \dcClean{} retained edits provide \dcAuditCleanPairs{} frame-edit pairs. We measure how the action changes across instructions by averaging six-dimensional pose distances between pairs of edits of the same frame, then weighting multi-edit frames equally. Saturation counts pose coordinates with magnitude at least one. Gripper overflow counts normalized commands outside $[0,1]$ before execution. The replay study below instead checks decoded commands. Larger differences between edits alone cannot establish which object the arm approaches.

\subsection{Paired reaches from identical simulator states}
\label{app:geometry}
We sampled the first four open chunks of OFT rollouts on starts 0-9 of \dcTasks{} tasks, yielding \dcAuditStates{} states independently of the training cache. Before each branch we restored the MuJoCo integration state, gripper accumulator and operational-space controller goal. The maximum end-effector discrepancy over \dcAuditReplay{} repeated replays was zero. In one Long task both instructions refer to the same bowl, leaving \dcAuditDistinct{} states with distinct objects.

For object $j$, let $a_j$ be the decrease in distance from the end effector to the object's initial position over eight actions. The requested object wins if $a_T>\max(0,a_B)$, and the familiar object wins if $a_B>\max(0,a_T)$. Ties and cases with no positive approach to either object remain in the denominator (\dcAuditTie\% for the bounded target on separable states). We compute the teacher response as the Euclidean norm of the flattened $8\times7$ chunk difference $c-p$ before execution.

\begin{suppTable}
\caption{Reaches grouped by teacher response, with 640 distinct-object states per quartile. Net is $a_T-a_B$ in cm. Residual cosine compares student and target displacements after subtracting the conditional displacement.}
\label{tab:pseudo_quartiles}
\begin{tabular*}{\linewidth}{@{\extracolsep{\fill}}lrrrrrrr@{}}
\toprule
Quartile & Mean $\norm{c-p}$ & Win $c$ (\%) & Win $y$ (\%) & Gain (\%) & Net $c$ & Net $y$ & Residual cosine\\
\midrule
Q1 & 0.1019 & 19.53 & 19.53 & $0.00$ & $-2.676$ & $-2.658$ & 0.4993\\
Q2 & 0.1643 & 28.28 & 29.22 & $+0.94$ & $-2.062$ & $-2.032$ & 0.5738\\
Q3 & 0.2701 & 38.44 & 42.03 & $+3.59$ & $-1.013$ & $-0.823$ & 0.7648\\
Q4 & 0.6430 & 48.44 & 59.53 & $+11.09$ & $+0.366$ & $+1.132$ & 0.8886\\
\bottomrule
\end{tabular*}
\end{suppTable}
The pooled trend in Table~\ref{tab:pseudo_quartiles} reflects both the mix of suites and variation within suites. On Spatial, the top quartile gains \dcAuditSpaQGain\% in Win. On Object, Win is unchanged in every quartile. On Long, Win falls in the top quartile.

\paragraph{Paired inference.}
For the \dcAuditSepStates{} separable states in Table~\ref{tab:pseudo_audit_main}, we average paired changes within each of \dcAuditSepTasks{} tasks. The mean change in approach is $+0.118$\,cm for the requested object ($p=0.1438$) and $-0.122$\,cm for the familiar object ($p=0.00614$). Two-sided Wilcoxon tests omit zero differences and use the exact sign distribution up to 50 nonzero pairs, then a normal approximation. We also replayed the first open chunk on ten starts per native task.

\subsection{Closed-loop execution of the teacher}
\label{app:closed}
We paired \dcAuditOnline{} episodes by task, prompt and start (15 tasks per suite, starts 0-19, seed 7). The teacher executes $y$ when finger width exceeds half the initial width and OFT's first normalized gripper command is at least $\dcAuditGripCut$. It executes OFT otherwise. This rule uses only information available at inference.

\begin{suppTable}
\caption{Closed-loop outcomes (\%). The mean includes Focused and excludes Object and Long. It covers a different set of tasks from the four-suite core average in Table~\ref{tab:cf_main}.}
\label{tab:online}
\begin{tabular*}{\linewidth}{@{\extracolsep{\fill}}lrrrrrrrr@{}}
\toprule
 & \multicolumn{2}{c}{Spatial} & \multicolumn{2}{c}{OOD} & \multicolumn{2}{c}{Focused} & \multicolumn{2}{c}{Mean}\\
\cmidrule(lr){2-3}\cmidrule(lr){4-5}\cmidrule(lr){6-7}\cmidrule(l){8-9}
Policy & \cfG{FG} & \cfS{FS} & \cfG{FG} & \cfS{FS} & \cfG{FG} & \cfS{FS} & \cfG{FG} & \cfS{FS}\\
\midrule
OFT & 8.00 & 1.00 & 6.33 & 0.00 & 33.67 & 13.67 & 16.00 & 4.89\\
VA-CAG & 28.00 & 7.00 & 12.67 & 0.67 & 52.00 & 12.67 & 30.89 & 6.78\\
Online teacher & 27.67 & 10.00 & 6.67 & 0.00 & 51.33 & 27.33 & 28.56 & 12.44\\
DeCAD (1x) & 21.00 & 5.33 & 3.67 & 0.33 & 43.33 & 16.67 & 22.67 & 7.44\\
DeCAD+SDL & 36.67 & 14.33 & 9.67 & 4.33 & 55.67 & 27.33 & 34.00 & 15.33\\
\bottomrule
\end{tabular*}
\end{suppTable}
The teacher's advantage over VA-CAG in FS passes all three tests on Focused. On Spatial, the task-level Wilcoxon test gives $p=\dcAuditTeacherSpaWil$. DeCAD+SDL matches or exceeds the teacher's FS on each suite in Table~\ref{tab:online}.

\clearpage
\section{Sensitivity, Transfer and Deployment}
\label{app:overlap}
\paragraph{Statistical units.}
We resample tasks within each suite (15 Spatial, 10 Object, 10 Long and 15 OOD), keeping starts and policies paired. We weight suites equally after averaging over starts and tasks. For each omission we recompute the mean without one task. These analyses condition on the trained policies.
 
\begin{suppTable}
\caption{Paired gains (\%) over matched BC with the same controller setting or over VA-CAG ($\omega=2$) with DeCAD+SDL. One-sided, unadjusted tests use episodes for McNemar and tasks for Wilcoxon and paired $t$.}
\label{tab:matched_tests}
\begin{tabular*}{\linewidth}{@{\extracolsep{\fill}}llcrrrr@{}}
\toprule
Comparison & Starts & Metric & Difference & McNemar $p$ & Wilcoxon $p$ & Paired $t$ $p$\\
\midrule
Matched, single pass & 0-49 & \cfS{FS} & $+0.900$ & $<0.001$ & 0.0625 & 0.0672\\
Matched, SDL & 0-49 & \cfG{FG} & $+8.017$ & $<0.001$ & 0.00073 & 0.00148\\
 & 0-49 & \cfS{FS} & $+3.700$ & $<0.001$ & 0.00293 & 0.01407\\
 & 0-49 & \cfG{BG} & $-10.050$ & $<0.001$ & 0.00087 & 0.00053\\
 & 0-49 & \cfS{BS} & $-11.200$ & $<0.001$ & $<0.001$ & $<0.001$\\
 & 20-49 & \cfS{FS} & $+3.722$ & $<0.001$ & 0.00195 & 0.01111\\
Matched, SDL, filtered & 20-49 & \cfS{FS} & $+5.577$ & $<0.001$ & 0.0625 & 0.09466\\
Tuned VA-CAG & 20-49 & \cfS{FS} & $+3.083$ & $<0.001$ & 0.0098 & 0.0166\\
\bottomrule
\end{tabular*}
\end{suppTable}
\paragraph{Instruction overlap and task sensitivity.}
We exclude exact matches to candidate edits before cleaning. The filtered comparison in Table~\ref{tab:matched_tests} covers 810 episodes from 27 tasks in three suites. No Object tasks remain. Within Spatial, all 47 completions by DeCAD+SDL on the five remaining tasks come from a single task. In a separate leave-one-out analysis, omitting the cup task changes the OOD FS difference against default VA-CAG to $-0.29\%$ while the four-suite difference remains positive at $+1.58\%$.

\paragraph{Single-factor SDL ablations (BG/BS and paired tests).}
On starts 0-49 (750 episodes/suite), full Spatial BG/BS and OOD BG/BS are $52.93 / 45.07\%$ and $63.33 / 54.27\%$ for DeCAD+SDL, $53.60 / 44.93\%$ and $62.80 / 56.93\%$ for No stage latch, $52.13 / 44.67\%$ and $65.07 / 58.27\%$ for No wrist, $53.07 / 44.13\%$ and $64.00 / 53.33\%$ for No projection, and $52.80 / 44.93\%$ and $63.47 / 54.00\%$ for No gripper latch. All unadjusted paired $p$-values (McNemar / Wilcoxon / paired $t$) on starts 0-49: vs.\ No wrist, DeCAD+SDL improves Spatial FG by $+5.067\%$ (one-sided $5.55\times 10^{-6} / 0.0391 / 0.0381$; two-sided $1.11\times 10^{-5} / 0.0781 / 0.0762$), Spatial FS by $+1.467\%$ (one-sided $0.0494 / 0.0469 / 0.0299$; two-sided $0.0989 / 0.0938 / 0.0598$), and lowers OOD BS by $4.000\%$ (two-sided $2.87\times 10^{-4} / 0.00488 / 0.0138$). Vs.\ No stage latch, Spatial FG is $-5.200\%$ lower (two-sided $3.75\times 10^{-6} / 0.0742 / 0.0433$), while OOD BS is $-2.667\%$ lower (two-sided $0.0119 / 0.0703 / 0.0577$; dev 0-19 $-5.333\%$, two-sided $0.00904 / 0.00391 / 0.00450$). All OOD FS discordant pairs occur on Task 05 (cup): 12/3 vs.\ No stage latch, 10/4 vs.\ No wrist, 8/2 vs.\ No projection, and 0/0 vs.\ No gripper latch.

\subsection{New basket-placement tasks}
\label{app:new}
We checked visibility, collisions and reachability for 30 starts per task using LIBERO-Object normalization and a 280-step horizon. Two instruction pairs shared 30 starts each with identical initial views.

\begin{suppTable}
\caption{New tasks (300 episodes per policy). Shared rates (\%) cover two instructions per start. Paired FS counts starts on which both instructions succeed.}
\label{tab:unseen_cf}
\begin{tabular*}{\linewidth}{@{\extracolsep{\fill}}lrrrrrrr@{}}
\toprule
Policy & \cfG{FG} & \cfS{FS} & \cfG{BG} & \cfS{BS} & \cfTag{cfGround}{\,Shared FG\,} & \cfTag{cfSuccess}{\,Shared FS\,} & \cfTag{cfSuccess}{\,Paired FS\,}\\
\midrule
OFT & 21.33 & 19.67 & 60.33 & 51.33 & 50.00 & 49.17 & 0/60\\
VA-CAG ($\omega=3$) & 26.67 & 9.00 & 55.67 & 28.33 & 49.17 & 22.50 & 0/60\\
VA-CAG ($\omega=2$) & 26.00 & 16.67 & 58.67 & 45.33 & 49.17 & 41.67 & 0/60\\
OFT+SDL & 21.33 & 19.67 & 59.67 & 51.67 & 50.00 & 49.17 & 0/60\\
Matched BC+SDL & 21.00 & 20.00 & 61.33 & 52.33 & 50.00 & 50.00 & 0/60\\
DeCAD (1x) & 27.00 & 20.00 & 61.67 & 54.00 & 50.00 & 50.00 & 0/60\\
DeCAD+SDL & 28.67 & 19.67 & 61.67 & 53.33 & 50.83 & 49.17 & 0/60\\
\bottomrule
\end{tabular*}
\end{suppTable}
All 59 DeCAD+SDL completions occurred under the two original prompts. Task-level Wilcoxon tests for FG give $p=0.375$ against OFT and $p=0.25$ against matched BC+SDL. The corresponding paired $t$-tests give $p=0.172$ and $0.161$.

\subsection{Timing and controller transfer}
\label{app:transfer}
We timed OFT at batch size one on an RTX 4090 D, synchronizing after each chunk (20 warmups and 200 timed chunks). Wall time includes preprocessing, both branches when applicable, switching and postprocessing. The VA-CAG serial estimate sums separate runs. Its ideal parallel time averages the slower branch per frame. Neither estimate includes communication.

For $\pi_0$-LIBERO we used the BF16 JAX checkpoint, seed 7 and starts 0-19. We applied SDL to the first five of 50 actions, scaling motion by its standard deviations and mapping gripper values $-1,+1$ to $1,0$. TF-CAG used $p+2.5(c-p)$. Base exceeded TF-CAG on Spatial FS (Wilcoxon $p=0.0098$, paired $t$ $p=0.0083$, McNemar $p<0.001$) and native SR (all three $p<0.001$).

\end{document}